%% file: main.tex
\documentclass{article}
\usepackage{standalone}
\usepackage{graphicx}
\graphicspath{ {./figures/} }
\usepackage{tikz}
\usepackage{hyperref}
\usepackage{authblk}
\usepackage[disable]{todonotes}
\usepackage{listings}
\usepackage{caption}
\usepackage{subcaption}
\usepackage{booktabs,threeparttable}
\usepackage{siunitx}
\usepackage{placeins}
\usepackage[T1]{fontenc}
\usetikzlibrary{calc}
\usepackage{floatrow}
\newsavebox{\codebox}

\title{The Plankton Imaging Format (PIF): \\ A Common Format, Library and Toolkit for Harmonizing \\ Image Data across Instruments and Deployments}

\author[1,*,\ddag]{Ankita Ravi Vaswani}
\author[2,4,*]{Christina H\"ubers}
\author[3]{Simon-Martin Schr\"oder}
\author[3]{Joelle Habib}
\author[2,4]{Ole~Johannsen}
\author[2,4]{Nick Lechtenbörger}
\author[3]{Asma Javaid}
\author[2,5]{Johann Schulze Tast}
\author[6,7]{Riccardo~Massei}
\author[3,\dag,\ddag]{Rainer Kiko}
\author[1,\dag,\ddag]{Klas Ove Möller}
\author[2,4,5,\dag]{Dagmar Kainmueller}
\author[2,4,5,\dag]{Lisa~Mais}
\author[2,4,\dag]{Peter Hirsch}

\affil[1]{Institute of Carbon Cycles, Helmholtz-Zentrum Hereon}
\affil[2]{Max Delbr\"uck Center for Molecular Medicine in the Helmholtz Association}
\affil[3]{GEOMAR Helmholtz Centre for Ocean Research Kiel}
\affil[4]{Helmholtz Imaging}
\affil[5]{Digital Engineering Faculty of the University of Potsdam}
\affil[6]{Helmholtz Centre for Environmental Research GmbH (UFZ)}
\affil[7]{German Centre for Integrative Biodiversity Research Halle-Jena-Leipzig (iDiv)}

\usepackage{biblatex}
\usepackage[dvipsnames]{xcolor}
\hypersetup{
  colorlinks=true,
  linkcolor={blue!70!black},
  citecolor={blue!70!black},
  urlcolor={blue!70!black},
  pdftitle={The Plankton Imaging Format (PIF): A Common Format, Library and Toolkit for Harmonizing Image Data across Instruments and Deployments},
  pdfauthor={Ankita Ravi Vaswani, Christina H\"ubers, Simon-Martin Schr\"oder, Joelle Habib, Ole Johannsen, Nick Lechtenbörger, Asma Javaid, Johann Schulze Tast, Riccardo Massei, Rainer Kiko, Klas Ove Möller, Dagmar Kainmueller, Lisa Mais, Peter Hirsch},
}
\usepackage{booktabs}
\usepackage{xltabular}
\usepackage{comment}
\usepackage{amssymb}

\newcommand{\grp}[1]{\multicolumn{3}{l}{\textbf{#1}} \\}
\newcommand{\ind}{\hspace{1em}} 
\usepackage{xspace}
\newcommand{\piflib}{\texttt{piflib}\xspace}
\newcommand{\email}[1]{\href{mailto:#1}{\textcolor{black}{\texttt{#1}}}}

\newlength{\panelshift}
\definecolor{codegreen}{rgb}{0.20,0.50,0.25}
\definecolor{codegray}{rgb}{0.45,0.45,0.45}
\definecolor{codeblue}{rgb}{0.10,0.25,0.65}
\definecolor{codepurple}{rgb}{0.55,0.20,0.55}
\definecolor{codebg}{rgb}{0.97,0.97,0.97}

\lstdefinelanguage{toml}{
  morecomment=[l]{\#},
  morecomment=[l][\color{codeblue}\bfseries]{[},
  morestring=[b]",
  morekeywords={true,false},
  sensitive=true,
}

\lstdefinestyle{codebase}{
  basicstyle=\ttfamily\scriptsize,
  backgroundcolor=\color{codebg},
  commentstyle=\color{codegray}\itshape,
  stringstyle=\color{codegreen},
  keywordstyle=\color{codepurple}\bfseries,
  breaklines=true,
  breakatwhitespace=false,
  columns=fullflexible,
  keepspaces=true,
  upquote=true,
  showstringspaces=false,
  frame=single,
  rulecolor=\color{codegray!50},
  framesep=3pt,
  xleftmargin=3pt,
  xrightmargin=3pt,
  aboveskip=0pt,
  belowskip=0pt,
}
\lstdefinestyle{tomlstyle}{style=codebase, language=toml}
\lstdefinestyle{pythonstyle}{style=codebase, language=Python}

\bibliography{refs}

\usepackage[margin=1in]{geometry}
\usepackage{parskip}

\date{}
\begin{document}

\maketitle

\begin{center}
  \vspace{-1.5em}
\small
$^{*}$ Equal contribution; author order among the co-first authors may be adjusted for individual use.
\\ $^{\dag}$ Equal supervision.
\\ $^{\ddag}$ Corresponding authors: Ankita Ravi Vaswani (\email{ankita.vaswani@hereon.de}), Rainer Kiko (\email{rkiko@geomar.de}), Klas Ove Möller (\email{klas.moeller@hereon.de}).
\end{center}

\section*{Abstract}
To investigate plankton and particle dynamics in terms of species diversity, ecosystem health, and carbon fluxes, a variety of \textit{in situ} imaging systems and benchtop instruments have been developed and deployed worldwide, with billions of images generated to date. However, each device generates data with its own format and metadata information, hindering integrative global mapping and monitoring efforts. To overcome this bottleneck, we propose the Plankton Imaging Format, PIF. PIF comprises a metadata schema that meets the demands of marine and freshwater biodiversity- and biogeochemistry analyses, along with a physical file format that allows scalable processing on high performance computing systems. To facilitate the adoption of PIF, we ship it with a thoroughly documented, comprehensive harmonization library, \piflib. We invite the community to engage and jointly develop it further towards broad consensus and streamlined integrative analyses, including comprehensive global mapping and monitoring.

\input{introduction}

\input{methods}

\input{results}

\input{discussion}

\section*{Acknowledgements}
We thank Timm Schoening, Kris Dreher and Christian Schiffer for helpful and productive discussions. This work was supported by the pilot project AqQua in the Helmholtz Foundation Model Initiative,  the German Research Foundation (DFG) Collaborative Research Center FONDA (SFB 1404, project no. 414984028), and the Helmholtz School for Marine Data Science (MarDATA).

\section*{Code availability}
The full Python library \piflib is available at \url{https://github.com/AqQua-Project/piflib}.

\section*{Data availability}
An example dataset, consisting of both unconverted and resulting converted data including image-set- and image level metadata is available at \url{https://github.com/AqQua-Project/piflib/tree/main/examples/data}. An example jupyter notebook running a pipeline from unconverted data to machine learning model training and evaluation is available at \url{https://github.com/AqQua-Project/piflib/blob/main/examples/notebook/plankton_classifier.ipynb}.

\section*{Author contributions}
Ankita Vaswani: Conceptualization, Methodology, Software, Validation, Writing---original draft, Visualization.
Christina Hübers: Conceptualization, Project Administration, Methodology, Software, Validation, Investigation, Writing---original draft, Visualization.
Simon-Martin Schr\"oder: Conceptualization, Methodology, Software, Validation, Writing---review \& editing.
Ole Johannsen: Software.
Riccardo Massei: Software.
Asma Javaid: Software.
Johann Schulze Tast: Investigation, Software.
Joelle Habib: Conceptualization, Validation.
Nick Lechtenbörger: Investigation, Validation, Writing---original draft.
Rainer Kiko: Conceptualization, Writing---review \& editing, Supervision, Funding Acquisition.
Klas Ove Möller: Conceptualization, Writing---review \& editing, Supervision, Funding Acquisition.
Dagmar Kainmueller: Conceptualization, Writing---review \& editing, Supervision, Funding Acquisition.
Lisa Mais: Conceptualization, Methodology, Supervision, Project Administration, Writing---original draft, Visualization.
Peter Hirsch: Conceptualization, Methodology, Software, Validation, Investigation, Supervision, Project Administration, Writing---original draft.

\section*{Author ORCIDs}
Ankita Vaswani: \url{https://orcid.org/0000-0001-5015-8525}\\
Christina Hübers: \url{https://orcid.org/0009-0008-4399-9439}\\
Simon-Martin Schr\"oder: \url{https://orcid.org/0000-0002-6603-9907}\\
Ole Johannsen: \url{https://orcid.org/0000-0002-7786-8516}\\
Riccardo Massei: \url{https://orcid.org/0000-0003-2104-9519}\\
Asma Javaid: \url{https://orcid.org/0009-0006-5894-7637}\\
Johann Schulze Tast: \url{https://orcid.org/0009-0006-7371-2051}\\
Joelle Habib: \url{https://orcid.org/0000-0001-9604-7927}\\
Nick Lechtenbörger: \url{https://orcid.org/0009-0006-4549-8633}\\
Rainer Kiko: \url{https://orcid.org/0000-0002-7851-9107}\\
Klas Ove Möller: \url{https://orcid.org/0000-0003-3118-2161}\\
Dagmar Kainmueller: \url{https://orcid.org/0000-0002-9830-2415}\\
Lisa Mais: \url{https://orcid.org/0000-0002-9281-2668}\\
Peter Hirsch: \url{https://orcid.org/0000-0002-2353-5310} 

\printbibliography

\appendix
\input{appendix}

\end{document}

%% file: introduction.tex
\section{Introduction}
\color{Black}

Planktonic organisms, single and multicellular, ranging in size from a few micrometers up to several centimeters, are found in all aquatic ecosystems~\cite{lombard_globally_2019}. They fulfill important functions in these ecosystems and in global biogeochemical cycles: Marine phytoplankton account for half of global primary production~\cite{Field1998}, together with zooplankton they form the basis of marine food webs~\cite{Naylor2021,Golden2021}, and play an essential role in oceanic carbon export~\cite{Maier-Reimer1996,Clements2023}.
Despite their importance, significant understanding of plankton dynamics, the effects of environmental stressors on plankton community composition, and carbon export remains elusive~\cite{Lin2026, Vereshchaka2026}. Aquatic imaging has emerged as a key technology to observe plankton at local and global scales~\cite{dugenneKeyLinkIron2026}, and climate change has made monitoring efforts more critical than ever~\cite{Cooley2022}.
Various imaging platforms---such as IFCB~\cite{Olson2007ifcb}, Plankton Imager~\cite{Scott2025pi}, UVP~\cite{Picheral2010uvp5,Picheral2022uvp6}, CPICS~\cite{Grossmann2015CPICS}, ISIIS~\cite{Cowen2008isiis}, and FlowCam~\cite{Sieracki1998flowcam}---have been deployed globally in recent years.
As a result, billions of images are now available and the amount of image data increases further daily. In principle, this data constitutes a highly valuable scientific resource for studying species diversity, ecosystem health, and carbon fluxes at global scale, and recent studies show the value of combining datasets from different imaging systems to this end~\cite{soviadan_marine_2024, fabienUbiquityInvertedGelatinous2024}.

The sheer volume of these data makes manual validation and analysis infeasible, necessitating large-scale automated approaches.
Most existing analysis pipelines are developed specifically for individual instruments or datasets~\cite{Panaiotis2026benchmarkpaper, sorochanPracticalGuidanceAutomated2026, schanz_robust_2023, decrop_automated_2025}. 
This hinders comprehensive mapping and monitoring efforts: Individual instruments target specific plankton size ranges and deployment settings, and hence analyses based on a single instrument provide only a partial view of plankton dynamics across organism sizes, habitats, and temporal scales. 
Moreover, the lack of data integration across instruments constitutes a roadblock towards leveraging the full potential of AI for image analysis: Benchmark datasets with validated annotations have driven the adoption of deep learning for plankton images (e.g., \cite{Elineau2024ZooScan, Romagnan2024ZooCAM, Orenstein2015whoiplankton}), but they typically stem from a single instrument. Consequently, current AI-based models, e.g.\ for classifying plankton species, are usually trained on instrument-specific data, thus generalizing poorly to different instruments and deployment characteristics and requiring costly, expert-time-intensive adaptations or retraining. 
But even at a smaller scale, the lack of standardization leads to inefficiencies and redundancies: Researchers may wish to leverage multiple existing community tools also in localized analysis workflows, like e.g.\ EcoTaxa~\cite{Picheral2017ecotaxa} for annotation, PSSDb~\cite{dugenne2024pssdb} for biogeochemical synthesis, and OBIS~\cite{obis2026} for biodiversity archiving, yet 
such workflows require independently converting their data into the formats required by each tool.
Interoperability is therefore essential---for streamlining individual analyses and data pipelines, for unlocking the potential of foundational AI, and for developing a comprehensive global picture of plankton biodiversity and biogeochemistry.

\begin{figure}[t]
    \centering   \includegraphics[width=\textwidth]{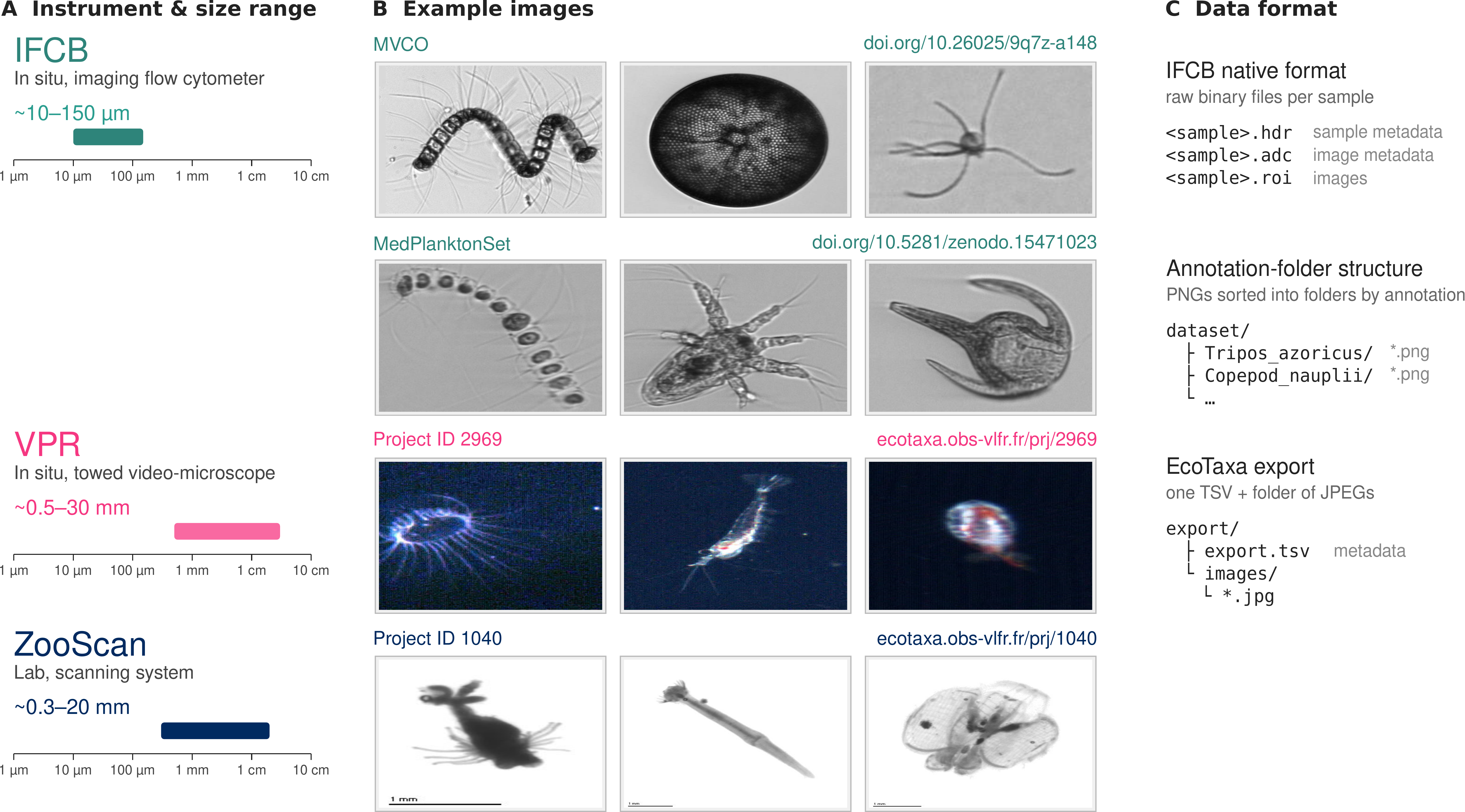}
    \caption{
    Aquatic imaging instruments and datasets differ strongly in size range, appearance and data format.
    \textsf{\textbf{A}}~Instruments (here IFCB, VPR and ZooScan shown as examples) cover a wide range of organism sizes and are designed for specific deployment settings; depending on the underlying technology, they offer varying levels of spectral resolution.
    \textsf{\textbf{B}}~Example images from the selected instruments illustrate the variability in visual appearance.
    \textsf{\textbf{C}}~The datasets also differ in how they are stored and described, such as raw binary files with separate header and image-metadata files (IFCB native format); PNGs sorted into folders by annotation; and metadata exported in TSV alongside JPEG images by EcoTaxa. This heterogeneity necessitates harmonization before the datasets can be combined.
    }
    \label{fig:instrument_examples}
\end{figure}

Data integration is hindered by vast heterogeneities across datasets: Data from different instruments---and possibly even from different deployments of the same instrument type---vary in metadata content and form (e.g., naming, data types, and units) as well as file structure and formats, with information often scattered across file headers, filenames, tables, READMEs, publications, or implicit domain knowledge (Figure~\ref{fig:instrument_examples}). 
Inconsistent annotations further complicate the integration process. To address different spellings and taxonomies, the community has recently started to adopt the WoRMS taxonomy~\cite{Worms2026,Montanares2026planktonzilla}. However, similar standardization efforts are lacking for primary metadata.
Consequently, data integration across instruments and deployments to date requires substantial manual effort. Even when data is pulled from platforms like EcoTaxa, which provides a single export format, semantics beyond WoRMS annotations remain partly non-interoperable due to a lack of standardization, or even unreported, such as spatiotemporal binning details that impact sampling volume and calculated abundances. This prevents data aggregation and comparison between data from diverse sources.

What is required for intercomparability and data integration is a standard in terms of (1)~a metadata schema that comprises the necessary information content for global mapping of plankton biodiversity and biogeochemistry, along with (2)~a physical file format that supports efficient storage and large-scale processing as, e.g.,\ in AI training. The latter constitutes a technical challenge as the data is usually composed of massive volumes of small individual images.
Existing standards only partly address these requirements: Dublin Core~\cite{DublinCore2026} and DataCite~\cite{DataCite2026} support discovery and citation but lack image-specific vocabularies and formats; Darwin Core~\cite{Wieczorek2012darwincore} provides controlled vocabularies and a standardized data structure but targets biodiversity-record publication rather than imaging or machine learning; Croissant~\cite{Akhtar2024Croissant} provides a machine-readable schema tailored for AI development, but beyond a vocabulary for dataset description, it merely supplies the means to map metadata rather than a normative frame to map onto, related tooling does not support commonly used bioimaging formats, and the on-disk storage layout is left unaddressed; OME-NGFF~\cite{moore2021ome-ngff} targets a small number of very large, multiscale biomedical images, the opposite data regime to plankton imaging, and requires a different set of metadata; iFDO~\cite{Schoening2022ifdo} comes closest, providing a metadata schema for marine imaging, but some essential features of plankton imaging are not captured -- e.g., iFDO does not support tracing an image back to a sample, yet sampling-volume information is required to calculate, e.g., plankton abundances and concentrations; and iFDO's JSON-based format does not scale efficiently.

Furthermore, proposing a standard format alone is not enough to achieve harmonized datasets. 
To foster the adaptation and collaborative evolution of a proposed standard towards a broadly accepted consensus, it needs to be complemented by an open-source data conversion library that assists domain experts in applying the metadata schema and converting their data to the standard physical format.
Implementing the harmonization process extends beyond simple name mapping and file format conversion: its merit depends on how well it resolves ambiguities and produces validated data products with complete fields that adhere to value ranges, consistent units, and vocabularies.
Existing tools cover individual aspects of this process: 
Frictionless Data~\cite{Karev2025frictionless}, OpenRefine~\cite{Delpeuch2026openrefine}, and Harmonia~\cite{Santos2026harmonia} support data harmonization and cleaning, Great Expectations~\cite{Gong2026greatexpectations} data quality validation, and Verbitsky et al.~\cite{Verbitsky2025} map free-text metadata to controlled vocabularies. 
However, their reliance on structured tabular inputs, coherent image datasets, or predefined schemas limits their direct applicability to heterogeneous plankton imagery and its associated metadata.

\begin{figure}[t]
	\centering
	\includegraphics[width=\linewidth]{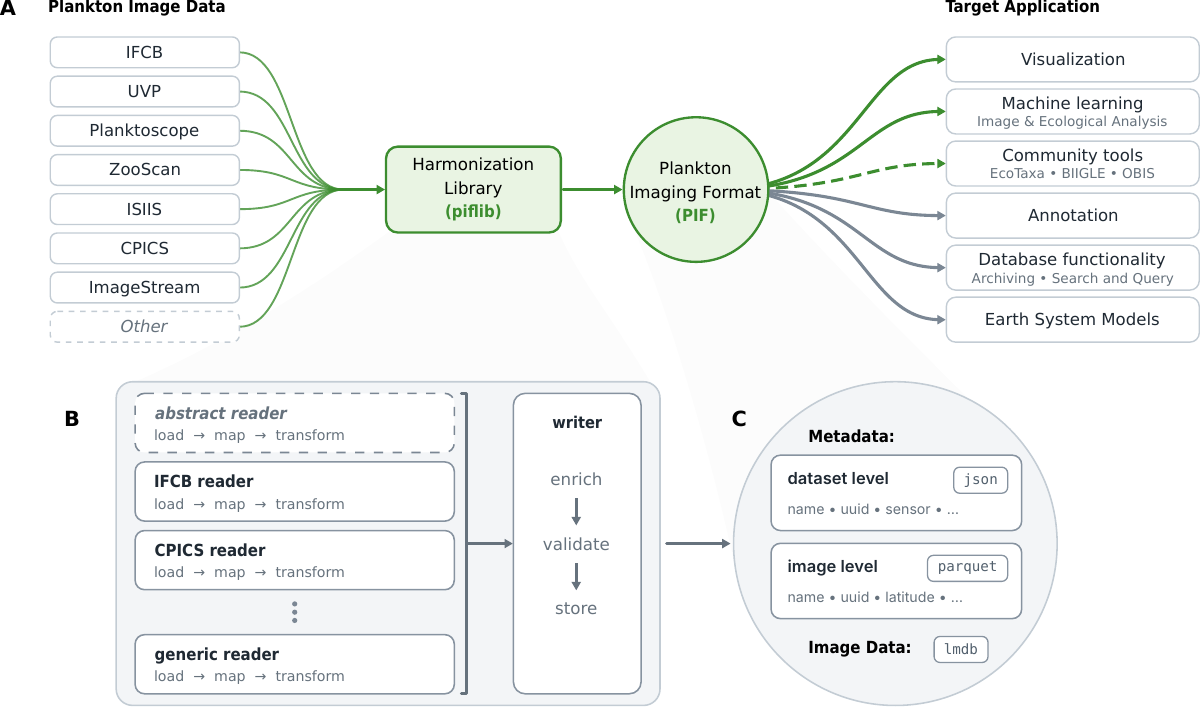}
	\caption{Overview of the proposed unified Plankton Imaging Format (PIF).
\textsf{\textbf{A}}~PIF within the existing tool ecosystem. Image data from diverse instruments are converted into PIF by the harmonization library (\piflib), and PIF in turn feeds downstream applications. Adapters and reference implementations target interoperability with community tools. Green lines indicate data flows that are already implemented, including EcoTaxa import and export and a browser-based image viewer.
\textsf{\textbf{B}}~Inside \piflib, instrument-specific readers (e.g., IFCB, CPICS) and a generic reader load source data, map metadata fields, and transform data to meet PIF’s value restrictions (e.g., datetime format or measurement units). The readers share an interface that wraps source-agnostic data enrichment (e.g., computing solar time from locality and timestamp) and validation, and is called automatically when converting to PIF.
\textsf{\textbf{C}}~Components of PIF: the metadata schema at the dataset level (json) and at the image level (parquet), and the image data itself (lmdb).}
	\label{fig:pif_in_ecosystem}
\end{figure}

To address this standardization- and harmonization gap, we propose the Plankton Imaging Format (PIF), a unified data format accompanied by a comprehensive library, \piflib, for its implementation and the harmonization required for multi-instrument integration (see Figure~\ref{fig:pif_in_ecosystem}).
PIF provides a domain-informed, sensor-agnostic metadata schema covering optical channel configurations, environmental provenance, and derived quantities, such as sampled water volume for abundance estimates. The schema further supports marine, freshwater and monoculture imaging applications, builds on iFDO where applicable, and enables the creation of FAIR~\cite{Wilkinson2016} and AI-ready~\cite{guo2026roadmap} datasets.
The physical storage format combines LMDB as an image container with Parquet metadata tables to support efficient random access at scale, which is essential for large-scale AI model development.
\piflib serves as the single source of truth for the format specification, ensuring versioning, documentation, and adjacent tooling remain in sync.
It further implements the actual harmonization: platform-specific readers transform heterogeneous data from major plankton imaging instruments
into a harmonized and validated PIF representation.
Additional components include adapters for EcoTaxa and Croissant, a PyTorch data loader, a reference deep-learning-based image analysis pipeline, and a browser-based image viewer.
All components are released as open-source software.
We present PIF as both a practical resource for the plankton imaging community and as a first step toward community consensus on a widely adopted standard.
We invite the community to help develop it further to support applications throughout the data life cycle, from acquisition to ecological analysis.

%% file: methods.tex
\section{The Plankton Imaging Format and Library}
PIF provides a sensor-agnostic metadata schema including naming, permissible values, and required fields, and an efficient, AI-ready storage layout, both described in Section~\ref{sec:pif_definition}. PIF is implemented for ease of use in \piflib, as described in Section~\ref{sec:piflib}. 
Code, further documentation and tutorials are available at \url{https://github.com/AqQua-Project/piflib}.

\subsection{Definition of PIF}
\label{sec:pif_definition}

\subsubsection{Unified metadata schema}
The PIF metadata schema defines dataset-level and image-level fields. A \textit{dataset} is any consistent and related collection of images. The following sections focus on the objectives behind the concrete choice and definition of fields, guided by the demands of ecological and biogeochemical analysis as well as AI development. To connect to the larger aquatic imaging community and related standardization efforts, we follow the iFDO naming pattern ("image-" and "image-set-" prefixes) and, where applicable, adopt iFDO field definitions. 
The complete schema, including data types, permissible values, whether a field is required, and whether it originates from iFDO, is provided in tabular form in Appendix~\ref{sec:metadata_schema_overview}. 

\paragraph{Dataset metadata. }%
To persistently identify datasets among potentially thousands, every dataset is assigned a UUID in addition to its required original name. To ensure provenance logging, data FAIRness and scientific integrity, PIF requires a dataset handle (e.g., public URL) and copyright and license information. To facilitate cross-dataset analysis and AI model training, PIF requires stating the specific sensor type and its family as well as a specification of image channels. To clarify which scientific questions a dataset may help answer, PIF optionally stores whether a dataset holds marine, limnic, or cultured samples, and from which geographic region a dataset stems (whereas \emph{per-image} geolocation is required, as described next). 

\paragraph{Image metadata. }%
Analogous to the dataset level, PIF requires every image to be assigned a UUID for persistent identification across datasets. Further requirements pertain to a dataset's suitability for ecological or biogeochemical analysis: latitude, longitude, depth, and a UTC timestamp. Pixel size is given in \unit{\micro\metre}. Image annotations are invaluable for both immediate research use and the development of AI tools.
In PIF, annotations can describe the full image or specific regions (e.g., species information and the presence of traits such as egg sacks), and one image may have multiple annotations. PIF largely follows iFDO's \verb|image-annotations|, but additionally supports pixel-wise segmentation masks. The masks are stored as instance label images, objects that don't overlap share a single channel, only requiring extra channels where objects overlap.
Annotated datasets often come with a predefined partition into training, validation, and test sets, most prominently benchmark datasets (e.g., \cite{Elineau2024ZooScan, Orenstein2015whoiplankton}). PIF records this partition per image in an optional field with fixed predefined values. Preserving the original partition keeps results comparable to those reported for the source dataset and prevents its test images from leaking into training when datasets are compiled for large-scale AI models.

\paragraph{Sampling bin metadata. }%
To use \textit{in situ} plankton observations quantitatively in ecological analyses, one needs to normalize by the volume of water sampled during image acquisition. With PIF, images can be explicitly linked to their sampling bin through an ID. The sampled water volume in liters then allows the calculation of abundances of observed plankton classes, biovolume, and carbon estimates in aquatic ecosystems. Because flow-through cytometers and static imagers operate differently and are both frequently deployed in \textit{in situ} contexts, the means to specify sampling bins must be flexible. PIF allows for explicit documentation of the binning method in a free text note and across spatial and temporal dimensions, while standardizing the volume unit such that datasets from different origins can be combined for analysis (see Appendix~\ref{sec:details_geospatial_metadata}).

\subsubsection{Unified storage format}\label{sec:image_storage}

\paragraph{Storage format for metadata. }%
Following recommendations on AI-readiness~\cite{Majithia2026, Batista2022}, we chose JSON for dataset-level metadata because it provides a machine-readable dataset description in an established encoding.
For image-level metadata, we chose Apache Parquet as it can support the scale of global plankton datasets. Its columnar storage enables effective compression and efficient analytical queries, as sampling regimes for large datasets demand. 

\paragraph{Storage format for image data. }%
Plankton imaging datasets consist of millions of small images.
Accessing each one individually overwhelms file-system limits, especially on HPC systems.
Therefore, a container format is needed.
Existing containers resolve this in different ways.
WebDataset~\cite{Aizman2019webdataset} packs samples into sequential shards streamed at high throughput, but this design prevents random access: samples can only be shuffled approximately within shards or a buffer.
This is a poor fit for our use case, where the data are huge and differ, e.g., in instrument, recording conditions, and location, so that AI model development requires highly variable sampling strategies, such as stratifying by instrument or region, weighting rare classes, or replaying a precomputed ordering, all of which need direct access to arbitrary individual images.
Random access could be added to sharded formats with a separately built index of image positions, but such an index has to be kept consistent with the shards and, in existing implementations, is held in memory by every reading process.
General-purpose scientific formats such as HDF5 and TIFF do allow random access, but reported speedups through chunking or staging depended on careful, workload-specific tuning~\cite{Oden2019}.
Parquet with images stored as binary values, as in the Hugging Face \texttt{datasets} library~\cite{lhoest-etal-2021-datasets}, is random-access capable in principle, but the smallest unit it reads is a row group, so retrieving a single image means reading and decoding many others.
We therefore chose LMDB, a memory-mapped key-value store that provides direct lookup of each record by key through an index stored in the same file, without further tuning, and supports concurrent reads from many data-loader workers.
We benchmark its performance in Section~\ref{sec:performance}.
LMDB allows each image and its associated metadata to be stored as a record keyed for direct lookup. This organization suits our collection of small, potentially variable-sized images and provides a straightforward basis for retrieving samples during AI training. Each image is stored as a Blosc2-compressed array, and image-level metadata are stored in the header of that array. A data loader therefore obtains these metadata together with the pixels, without additional I/O, and can choose to provide them to a model as further inputs that may help it discern relevant patterns.
If provided, pixel-wise masks are stored in a sub-database of the same LMDB file under the same keys as the corresponding images.

\subsubsection{AI-readiness of PIF}
We designed PIF to comply with AI-readiness recommendations, which we underscore below by matching PIF against respective criteria. In line with the scope of our work -- proposing a format, not publishing a dataset -- we only enforce principles that pertain to a dataset's format, not its acquisition, content, or publication. Table \ref{tab:ai_readiness_eval} displays the assessment. PIF meets the criteria of FAIRness \cite{Wilkinson2016, Hiniduma2024, ESIPDataReadinessCluster2022, Majithia2026, Clark2024.10.23.619844} (\textit{Accessibility} excluded for the above reason), efficiency \cite{Hiniduma2024}, and integrity verification \cite{Clark2024.10.23.619844, ESIPDataReadinessCluster2022} fully. Except for not (yet) enforcing a controlled taxonomic vocabulary for annotations, PIF fosters alignment between heterogeneous data \cite{guo2026roadmap, Majithia2026} through the use of sensible typing, permissible value sets, and other value constraints.
\begin{table}[h]
    \centering
    \caption{AI-readiness of PIF, assessed against the FAIR principles and AI-readiness criteria from the literature. \checkmark means the criterion is fulfilled, $\sim$ partially fulfilled; the last column states how PIF supports it.}
    \label{tab:ai_readiness_eval}
    \begin{tabularx}{\textwidth}{l c X}
        \toprule
        \textbf{Criterion} & \textbf{Assessment} & \textbf{Support} \\
        \midrule
        \grp{FAIR~\cite{Wilkinson2016}}
        \ind Findable       & \checkmark & PIDs for images and datasets; rich, searchable metadata \\
        \ind Interoperable  & \checkmark & Formal, accessible, broadly applicable file formats; usage of FAIR vocabulary through iFDO \\
        \ind Reusable       & \checkmark & Adoption of domain-standards (iFDO); required fields for license \& provenance statements \\
        \midrule
        \grp{Alignment \cite{guo2026roadmap, Majithia2026}}
        \ind Controlled vocabularies & $\sim$ & Enums for sensor type, data splits, and, though not enforced, region \\
        \ind Other value constraints & \checkmark & UTC timestamps; explicit units for pixel size, sample volume, depth; value ranges for depth and coordinates \\
        \ind Typing constraints      & \checkmark & Fixed, narrow types for every field \\
        \midrule
        \textbf{Integrity verification~\cite{Clark2024.10.23.619844, ESIPDataReadinessCluster2022}} & \checkmark & iFDO field \texttt{image-hash-sha256} \\
        \midrule
        \grp{Efficiency~\cite{Hiniduma2024}}
        \ind Structure    & \checkmark & Normalized structure, e.g., separation of dataset, image-level, and annotation metadata \\
        \ind File formats & \checkmark & Parquet and LMDB are storage- and access-efficient \\
        \bottomrule
    \end{tabularx}
\end{table}

\subsection{PIF Library}\label{sec:method_library}
\label{sec:piflib}
The \piflib Python library implements the unified metadata schema and storage format, acting as the single source of truth. It enables loading a wide variety of source formats first into memory, where the metadata fields are already mapped to PIF fields. It further applies transformations to meet the requirements at the value level, such as timestamp encoding or value ranges. It then automatically enriches the data, for example by automatic UUID creation, and by fields that can be deduced from others, like solar time from time and location, and \verb|image-region| from coordinates, either as Longhurst provinces \cite{Longhurst1995} in a marine environment, or as a combination of the 12 major habitat types and 8 geographical realms defined by \cite{Abell2008}. Lastly, it persists the data in the PIF storage layout. See Figure \ref{fig:pif_in_ecosystem}\textbf{B} for an overview. 

The metadata schema is implemented with Pydantic \cite{pydantic_validation} models, which are typed Python classes with additional parameters defining, for example, value ranges for thorough data validation. These models also serve as the source for automated versioning and documentation, ensuring the specification and tooling stay in tune and underscoring the public repository as the basis for active, community-involved development. 

\subsubsection{Unified programming interface}
For future extensibility and ease of development and use, the core of \piflib is a single interface implemented for all supported source formats in dedicated modules. This architecture hides differences between source data formats, giving users the same public interface regardless of data origin: \verb|.metadata| and \verb|.images| provide intuitive in-memory access.
Shared routines enrich and validate the metadata provided by the readers.
In addition to data types, formatting, and value ranges, validation asserts that images are arranged channel-first and that the dimensions match \verb|image-set-channels|. As demonstrated in Figure~\ref{fig:conversion-code-snippet}, the readers also share the same interface for data chunking and parallelization: a single, efficient procedure to convert any source format to PIF. Defining these procedures in one place also aligns with software best practices like DRY (don't repeat yourself) and improves maintainability and testability, future-proofing the codebase.
\begin{figure}[h]
\begin{lrbox}{\codebox}
  \begin{minipage}{0.58\linewidth}
    \begin{lstlisting}[style=pythonstyle, aboveskip=0pt, belowskip=0pt,
                       xleftmargin=0pt, xrightmargin=0pt]
from piflib.core import open_image_set

# folder with an image-set.toml 
# and /raw for the source data
my_image_set_path = "path/to/my-image-set"

# I/O during reading/writing is handled safely
with open_image_set(my_image_set_path, reader="ecotaxa") as image_set:
    image_set.write_to("path/to/output", n_workers=8) # convert to PIF\end{lstlisting}
  \end{minipage}
\end{lrbox}
\floatbox[{\capbeside\thisfloatsetup{capbesideposition={right,top},capbesidewidth=0.38\linewidth}}]{figure}[\FBwidth]
  {\caption{Converting a dataset to PIF with \piflib. The reader is chosen by name, here e.g.\ for Ecotaxa exports. All readers share this interface. The conversion is split into chunks and run in parallel over the given number of workers.}\label{fig:conversion-code-snippet}}
  {\usebox{\codebox}}
\end{figure}

\subsubsection{Source format readers}
Currently, \piflib implements five source format readers: for IFCB, CPICS, EcoTaxa exports, PIF itself, and a generic reader. The generic reader lets users load common dataset layouts and supports a wide variety of image, text, and tabular file formats with configurable combinations of delimiters and encodings, and tolerates arbitrary nesting of folder archive structures and metadata location, even when compartmentalized or spread across different levels. For cases where, for example, not all metadata required by PIF is readily available (e.g., when fields need to be computed), or the limits of the reader's flexibility in file discovery are reached, the generic reader can also be made to call custom pre-processing functions. 
All reader configuration can be stored alongside the respective dataset metadata. 

\begin{figure}
    \centering    \includegraphics[width=\linewidth,height=0.35\textheight,keepaspectratio]{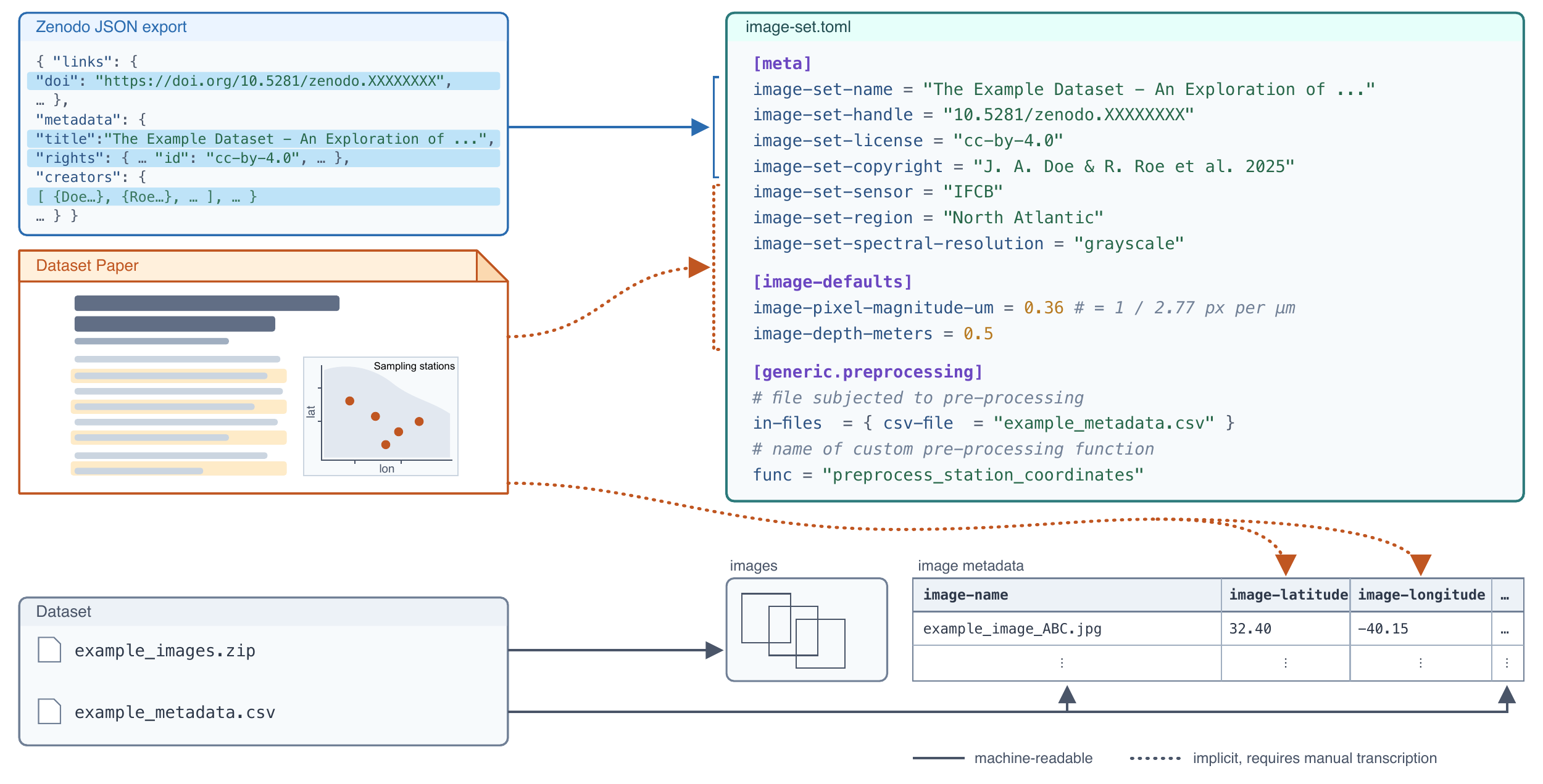}
    \caption{PIF makes acquisition context explicit, which is otherwise often not machine-readable and is hidden in accompanying material, but becomes relevant as soon as data from different instruments and deployments are pooled. In this example, the sensor, its spectral and pixel resolution, geo-region, and sampling depth need to be inferred from a paper (or dataset title). \piflib allows setting default values, e.g., when it applies to all images or as a fallback for missing values. When this is not sufficient, pre-processing functions can be registered with the generic reader. The example paper here only provides coordinates for sampling stations; thus, the pre-processing maps an image's sampling station to \texttt{image-latitude} and \texttt{image-longitude}.}
    \label{fig:flow_implict_data_sources}
\end{figure}

When preparing datasets for PIF, users may need to manually specify required dataset-level metadata, defaults, or reader configuration, as demonstrated in Figure \ref{fig:flow_implict_data_sources}. For example, it is not common to encode sensor information as metadata, at least not for datasets from a single deployment, and thus the user may need to specify \verb|image-set-sensor| manually. Another example is that some instruments exclusively sample surface water, which is then typically only stated in accompanying material such as dataset papers as opposed to systematically storing depth as metadata;  In this case, again, the required depth information needs to be provided by the user, e.g.\ by specifying a default \verb|image-depth-meters|. To facilitate manual specification, 
\piflib accepts dataset metadata and reader configuration in TOML. 

%% file: results.tex
\section{PIF Use Cases and Toolkit}
In this section, we report how we used PIF for multi-instrument dataset harmonization, benchmark its performance when processing at scale on high-performance computing systems, and present an extendable toolkit towards establishing an ecosystem for adoption and collaborative expansion by the community. 

\subsection{Harmonization across instruments and datasets}\label{sec:multi_instrument_data_and_model}
Using PIF, we harmonized approximately \qty{8}{\text{billion images}} collected in a large-scale community effort with almost 200 collaborators as part of the \href{www.aqqua.life}{Aquatic Life Foundation Project}. 
The data covers more than \num{20} different imaging instruments,
including, among others, the PlanktonImager, IFCB, CPICS, ISIIS, UVP, GelTraps, ROSINA, and ZooScan. 
Due to moratorium agreements with data contributors, the complete dataset will be made openly available in follow-up work.

\subsection{Scalable Processing on HPC}\label{sec:performance}
Besides random access to individual images, which LMDB provides by design (Section~\ref{sec:image_storage}), large-scale processing on HPC systems, whether model training or other data analysis pipelines, places three performance requirements on the image container:
(i)~fast sequential reading, for passes over the whole collection such as feature extraction, inference or quality control;
(ii)~enough throughput that reading never slows down the computation, e.g., keeps the GPUs busy during training; and
(iii)~scalability to many compute nodes that read concurrently from a shared parallel file system.
To test these, we compared the read throughput of LMDB on the JUPITER\footnote{https://www.fz-juelich.de/de/jupiter} exascale HPC system with WebDataset, the established format for streaming.
Read throughput depends only on the number and size of the images not on their content. We therefore generated a \qty{5}{TB} dataset of 0.56~billion images whose sizes follow the distribution of our multi-instrument collection (Section~\ref{sec:multi_instrument_data_and_model}), with copies stored in both formats.
We compared two standard access patterns: sequential reads (which also allows for streaming reservoir shuffling for limited randomized sampling), and fully random access to individual images.
The cluster's file system is shared with other users, so throughput, in particular for random access, varied with the overall load.

The results are shown in Table~\ref{tab:format_throughput}.
For sequential reads (with and without the reservoir shuffle), both formats deliver several hundred thousand images per second and compute node; at this rate, any typical processing step is limited by its computation rather than by reading (requirement i).
With our data loader (Section~\ref{sec:data_loader}) and the DINOv3~\cite{Siméoni2025dinov3} augmentation pipeline, even fully random reads delivered at least twice the images per second that training a ViT-B consumes; the loader was then limited by the CPU time of the image augmentation, not by reading (requirement ii).
This is consistent with our training runs, which reached around \qty{85}{\percent} GPU utilization on JUPITER and were CPU bound.
Streaming throughput per node stayed in the same range from 1 to 16 compute nodes, so the file system did not become a bottleneck at this scale (requirement iii).
LMDB thus matches a dedicated streaming format where streaming suffices, and in addition provides the random access that our sampling strategies need, without a separately maintained index.

\begin{table}%
\centering
\caption{Read throughput of LMDB and WebDataset in images per second \emph{per compute node} (total throughput divided by the number of nodes; 4 GPUs per node, 14 loader processes per GPU, exact numbers depend on the load on the shared file system). Each cell gives the lowest and highest value over runs with 1 -- 16 nodes; random access was measured repeatedly on different days. Model training (DINOv3 ViT-B) consumes about 1,200 images per second and node (300 per GPU).}
\label{tab:format_throughput}
\begin{tabularx}{0.8\textwidth} {
   >{\hsize=1.2\hsize\raggedright\arraybackslash}X
   >{\hsize=0.75\hsize\raggedleft\arraybackslash}X
   >{\hsize=1.0\hsize\raggedleft\arraybackslash}X  }
\toprule
Access pattern & LMDB (img/s) & WebDataset (img/s) \\
\midrule
Sequential \& Reservoir shuffle & 530k--770k & 520k--980k \\
Random & 2,9k--23k\tnote{a} & not supported\tnote{c} \\
\bottomrule
\end{tabularx}
\end{table}

\subsection{PIF Toolkit}
We provide basic tooling around PIF, serving as a starting point to foster adoption and toolkit expansion by the community.  

\subsubsection{Browser-based Image Viewer}
\label{sec:image_browser}
We built a lightweight web application to enable simple browsing through PIF datasets.
The tool provides an overview page with dataset-level summary statistics and charts (acquisition timeline, depth distribution, geographic coverage, annotation label distribution, and pixel-intensity distribution), and a paginated gallery view with filtering and sorting by date, depth, and annotation label; selecting a thumbnail opens a full-resolution multi-channel detail view alongside its metadata.
All filtering and aggregation is pushed down into SQL queries against the Parquet files (via DuckDB), so no bulk metadata is ever loaded into the application's memory, and only the images needed for the current page are decoded from LMDB.
Because the browser operates on the same physical files that also lend themselves to AI training and other HPC processing (Sec.\ \ref{sec:performance}), exploring a dataset requires no export or duplication step, and any PIF dataset---regardless of sensor(s) or size---can be inspected with the same tool.

\subsubsection{Data Loader}
\label{sec:data_loader}
We provide a PyTorch dataset and dataloader package that reads directly from PIF, so that AI models can be trained without first materializing the data into another format.
The design separates three independent concerns: a sampling policy that decides which samples to draw and in what order (sequential, index-based, or weighted), an IO layer that turns each request into one or more contiguous LMDB reads, and a streaming reservoir shuffle that decorrelates samples with bounded memory.
Both map-style and iterable-style datasets are supported, along with worker- and rank-aware sharding for multi-GPU training, and datasets can be resumed mid-epoch by advancing to an arbitrary offset.
The index-based sampling path also serves curation and metadata-driven sampling workflows where a precomputed ordering over the dataset is replayed.
We used this data loader for the throughput and GPU utilization experiments in Section~\ref{sec:performance}.

\subsubsection{Integration with EcoTaxa}\label{sec:ecotaxa}
EcoTaxa~\cite{Picheral2017ecotaxa} is a widely used web-based platform for plankton image annotation and machine classification. For interoperability with EcoTaxa,  \piflib includes tooling to feed PIF data into EcoTaxa, as well as converters to read EcoTaxa-exported data (both exports via API and via GUI) into PIF.  
Users can thus convert past and existing Ecotaxa projects to PIF, e.g.\ for downstream analysis or model training, and can upload PIF datasets to EcoTaxa, e.g.\ for annotation/validation and subsequent publication of occurrence data to OBIS~\cite{obis2026} and GBIF~\cite{gbif2026}.

\subsubsection{Croissant Description}
\piflib includes a versioned, validated Croissant dataset description that facilitates automated dataset discovery and makes image- and dataset-level metadata automatically loadable by MLCommon's Python package \texttt{mlcroissant}, so compatible third-party tools can read it instantly. This could help point the broader computer vision community to plankton imaging challenges.
However, as of today, \texttt{mlcroissant} cannot load LMDB. The Croissant dataset description for PIF nonetheless includes a definition of an image record set for documentation purposes.

\subsubsection{Tutorial Notebook}
We provide a simple tutorial notebook that walks through a typical workflow end to end.
It starts from two small public, differently formatted datasets:
a PlanktoScope sample from the Baltic Sea distributed as an EcoTaxa export, and ZooScan20, a zip archive of class folders.
Each set is described in a short \texttt{image-set.toml} file and converted into PIF, after which both can simply be read through the same interface.
A small PyTorch classifier is trained on ZooScan20, using the capture times stored in the converted metadata to hold out whole days instead of random images.
The model is then applied to the PlanktoScope images (or any other PIF-formatted data).

%% file: discussion.tex
\section{Outlook and Conclusion}
We propose the Plankton Imaging Format, PIF, as a unified format for plankton imaging data across instruments and deployments. PIF makes data from different instruments and deployments intercomparable, thus allowing comprehensive global analyses across the scale- and depth range as well as multi-instrument AI model development. We ship comprehensive harmonization functionality as a user-friendly Python library, \piflib. To date, harmonization tackles image- and primary metadata. Future work includes automated conversion of annotation labels to the WoRMS taxonomy.

Around the format and library, we have built a first set of tools, comprising an image viewer, a PyTorch data loader, and interoperability with EcoTaxa, on which the community can build further. We explicitly invite community feedback and contributions, both to the format itself and to the toolkit, e.g. through the code repository and its requests and discussion features, towards a community-governed specification covering image and metadata requirements as well as comprehensive interoperability.

%% file: appendix.tex
\newpage \section{Appendix}

\subsection{Complete metadata schema}\label{sec:metadata_schema_overview}
\input{schema}
\FloatBarrier

\newpage
\subsection{Details for implementation of image-bin-volume}\label{sec:details_geospatial_metadata}
Core Concept: \verb|image-bin-volume| is a temporal or spatial aggregation of images for which the total sampled water volume is defined. Each image belongs to exactly one bin. The bin-volume represents the total volume of water sampled in that bin. 
Use cases:
    \begin{enumerate}
        \item Abundance calculation: particles per \unit{\cubic\metre} = (count / image-bin-volume)*1000
        \item Biomass: biomass per \unit{\cubic\metre} = (sum(biomass) / image-bin-volume)*1000
        \item Size distribution normalized by volume
        \item Geospatial extrapolation: requires volume-normalized estimates
    \end{enumerate}
Instruments can be grouped by imaging principle. Each group shares a common volume formula; the key difference is which metadata variables feed into it. \verb|image-bin-volume| which is the same for all images belonging to the same bin.
\begin{table}[h]
    \renewcommand{\TPTminimum}{\textwidth}
    \begin{threeparttable}
    \caption{Image-bin normalization definitions based on instrument type. For each instrument group, the formula gives the value of \texttt{image-bin-volume}, i.e.\ the total water volume sampled by all images in a bin; the last column states how images are typically grouped into bins.}
    \label{tab:Image-bin-volume definitions based on Instrument Type}
    \begin{tabularx}{\textwidth}{lXl}\toprule
         Group & Formula & Primary binning\\\midrule
         \textit{In situ} imagers & imageVolume $\times$ imageNumber & Depth, time or distance\\
         Flow cytometers & flowRate $\times$ lookTime & Per acquisition run\\
         Nets & sampledVolume $\times$ subsamplingFraction\tnote{a} & Per sample\\
         Sediment gel traps & imagedArea $\times$ deploymentDuration\tnote{b} & Per trap deployment\\\bottomrule
    \end{tabularx}
    \begin{tablenotes}\footnotesize
        \item[a] subsamplingFraction is the fraction of the catch that was imaged
        ($0 < f \le 1$), not its reciprocal. Example: a net filters 100\,m$^3$ and a
        representative quarter of the catch is imaged, so subsamplingFraction $= 0.25$
        and the image-bin volume is $100 \times 0.25 = 25$\,m$^3$. The raw count from
        that quarter is divided by 25\,m$^3$ to get a concentration. If the split is
        recorded as a split factor (here 4), divide by it instead: $100/4 = 25$\,m$^3$.
        \item[b] For gel traps the normalization is an area $\times$ time, not a volume.
        imagedArea is the gel collection area covered by the analysed images, not the
        full trap opening. deploymentDuration is how long the trap was collecting.
        Dividing counts by this product gives particle flux
        (e.g.\ particles\,m$^{-2}$\,d$^{-1}$).
    \end{tablenotes}
    \end{threeparttable}
\end{table}

%% file: schema.tex
\begingroup
\footnotesize
\setlength{\tabcolsep}{4pt}
\setlength{\LTleft}{-1.5cm}
\setlength{\LTright}{-1.5cm}
\begin{xltabular}{\dimexpr\textwidth+3cm\relax}{l >{\raggedright\arraybackslash}p{1.9cm} >{\raggedright\arraybackslash}X l >{\centering\arraybackslash}p{1.1cm} >{\raggedright\arraybackslash}X}
\caption{Dataset-level metadata fields. The \texttt{image-set-} prefix aligns the names with iFDO. Required fields must be provided, optional fields may be, and auto-derived fields are filled in by \piflib. A checkmark in the \emph{From iFDO} column marks fields adopted from iFDO.}\label{tab:image-set}\\
\toprule
\textbf{Field name} & \textbf{Data type} & \textbf{Unit / format / value restrictions} & \textbf{Status} & \textbf{From iFDO} & \textbf{Description} \\
\midrule
\endfirsthead
\toprule
\textbf{Field name} & \textbf{Data type} & \textbf{Unit / format / value restrictions} & \textbf{Status} & \textbf{From iFDO} & \textbf{Description} \\
\midrule
\endhead
\bottomrule
\endfoot
\texttt{image-set-name} & string &  & Required & \checkmark &  \\
\texttt{image-set-handle} & string &  & Required & \checkmark &  \\
\texttt{image-set-copyright} & string &  & Required & \checkmark &  \\
\texttt{image-set-channel} & list of objects (\texttt{name}, \texttt{kind} + other optional fields) & Allowed values for \texttt{kind}: “brightfield”, “darkfield”, “fluorescence” & Required &  & One entry per channel \\
\texttt{image-set-sensor} & string &  & Required & \checkmark & Name of the specific device used to record the images (e.g., “CPICS-6MP”, “UVP5-HD”) \\
\texttt{image-set-sensor-family} & string &  & Required &  & Name of the more general device type used to record the images (e.g., “CPICS”, “UVP5”) \\
\texttt{image-set-spectral-resolution} & string & Allowed values: “grayscale”, “rgb”, “multi-spectral” (4-10 channels), “hyper-spectral” (\textgreater{} 10 channels) & Required & \checkmark &  \\
\midrule
\texttt{image-set-aquatic-system} & string & Allowed values: “marine” or “limnic” & Optional &  &  \\
\texttt{image-set-region} & string &  & Optional &  &  \\
\texttt{image-set-contact} & string &  & Optional &  & Contact information \\
\texttt{image-set-culture} & object (\texttt{lab} + other optional fields, e.g., \texttt{strain-number} or \texttt{medium}) &  & Optional &  & Only include if the images are of specimens from a culture \\
\texttt{image-set-bin-strategy} & string &  & Optional &  & If bins available, human-readable description of the binning strategy, for example binning by a certain number of lat/lon degrees \\
\midrule
\texttt{image-set-uuid} & string & UUID & Auto-derived & \checkmark &  \\
\texttt{image-set-num-items} & integer &  & Auto-derived &  &  \\
\texttt{image-set-with-source-dataset-split} & boolean &  & Auto-derived &  & Whether information on a data split is available \\
\end{xltabular}

 \newpage
\begin{xltabular}{\dimexpr\textwidth+3cm\relax}{l >{\raggedright\arraybackslash}p{1.9cm} >{\raggedright\arraybackslash}X l >{\centering\arraybackslash}p{1.1cm} >{\raggedright\arraybackslash}X}
\caption{Image-level metadata fields. Status and iFDO columns as in Table~\ref{tab:image-set}. \texttt{image-annotations} follows the iFDO definition with additional support for segmentation masks.}\label{tab:image-level}\\
\toprule
\textbf{Field name} & \textbf{Data type} & \textbf{Unit / format / value restrictions} & \textbf{Status} & \textbf{From iFDO} & \textbf{Description} \\
\midrule
\endfirsthead
\toprule
\textbf{Field name} & \textbf{Data type} & \textbf{Unit / format / value restrictions} & \textbf{Status} & \textbf{From iFDO} & \textbf{Description} \\
\midrule
\endhead
\bottomrule
\endfoot
\texttt{image-name} & string &  & Required & \checkmark &  \\
\texttt{image-latitude} & float & Decimal degrees & Required & \checkmark &  \\
\texttt{image-longitude} & float & Decimal degrees & Required & \checkmark &  \\
\texttt{image-altitude-meters} & float & Meter (negative if below sea level) & Required & \checkmark &  \\
\texttt{image-datetime} & string & UTC & Required & \checkmark &  \\
\texttt{image-pixel-size-um} & float & Micrometer & Required &  & Average side-length of one pixel (assuming squares) in micro-meters \\
\midrule
\texttt{image-annotations} & list of objects (\texttt{labels}, \texttt{shape}, \texttt{object-id}, \texttt{coordinates}) & Allowed values for \texttt{shape}: “WHOLE\_IMAGE”, “POLYGON”, “MASK” & Optional & \checkmark (with alterations) &  \\
\texttt{image-source-dataset-split} & string & Allowed values: “train”, “test”, “validation” & Optional &  & Which data split the image was assigned to in the original dataset \\
\texttt{image-source-area-um} & float & Micrometer & Optional &  & Area of the object in square micrometers, as reported by instrument / preprocessing \\
\midrule
\texttt{image-uuid} & string & UUID & Auto-derived & \checkmark &  \\
\texttt{image-region} & string & Longhurst province / Abell’s major habitat type + geographic realm & Auto-derived &  &  \\
\texttt{image-lmdb-key} & integer &  & Auto-derived &  &  \\
\texttt{image-height} & integer & Image height in number of pixels & Auto-derived &  &  \\
\texttt{image-width} & integer & Image width in number of pixels & Auto-derived &  &  \\
\end{xltabular}
 
\begin{xltabular}{\dimexpr\textwidth+3cm\relax}{l >{\raggedright\arraybackslash}p{1.9cm} >{\raggedright\arraybackslash}X >{\raggedright\arraybackslash}X}
\caption{Volume-bin metadata fields. These are all optional; however, if any are used, \texttt{image-bin-id} should be present.}\label{tab:volume-bin}\\
\toprule
\textbf{Field name} & \textbf{Data type} & \textbf{Unit / format / value restrictions} & \textbf{Description} \\
\midrule
\endfirsthead
\toprule
\textbf{Field name} & \textbf{Data type} & \textbf{Unit / format / value restrictions} & \textbf{Description} \\
\midrule
\endhead
\bottomrule
\endfoot
\texttt{image-bin-id} & string &  & Unique identifier of bin \\
\texttt{image-bin-volume-liters} & float & Liter &  \\
\texttt{image-bin-lat-\textless{}min\textbar{}max\textgreater{}} & float & Decimal degree & Southern\textbar{}northern latitude boundary \\
\texttt{image-bin-lon-\textless{}min\textbar{}max\textgreater{}} & float & Decimal degree & Western\textbar{}eastern longitude boundary \\
\texttt{image-bin-depth-\textless{}min\textbar{}max\textgreater{}} & float & Meter & Shallower\textbar{}deeper depth boundary \\
\texttt{image-bin-datetime-\textless{}start\textbar{}end\textgreater{}} & string & UTC &  \\
\end{xltabular}
\endgroup